\documentclass[11pt]{article}
\PassOptionsToPackage{hyphens}{url}
\usepackage[preprint]{acl}
\usepackage{times}
\usepackage{latexsym}
\usepackage[T1]{fontenc}
\usepackage[utf8]{inputenc}
\usepackage{microtype}
\usepackage{inconsolata}
\usepackage{graphicx}
\usepackage{amsmath}
\usepackage{booktabs}
\usepackage{makecell}
\usepackage{enumitem}

\hypersetup{pdftitle={Learner Insight Tracing: Natural Language Knowledge States that Predict Future Work},pdfauthor={Juliette Woodrow, Zikun Zhu, Chris Piech}}

\title{Learner Insight Tracing: \\ Natural Language Knowledge States that Predict Future Work}

\author{
Juliette Woodrow \\
Stanford University
\And
Zikun Zhu \\
Stanford University
\And
Chris Piech \\
Stanford University
}

\begin{document}
\maketitle
\begingroup
\renewcommand{\thefootnote}{}%
\footnotetext{Accepted for publication in the \emph{Journal of Learning Analytics} as a LAK 2027 full research paper. This is the authors' version in a two-column layout. The text closely matches the manuscript accepted for publication with a few minor edits to match the different formatting. Code and prompts: \url{https://github.com/juliettewoodrow/learner-insight-tracing}.}%
\endgroup
\begin{abstract}
Summarizing what a student understands is at the heart of nearly every task in education, yet reliably automating this process has remained a grand challenge. Large language models offer a new opportunity: they can ingest rich records of student work and produce concise natural-language summaries that are interpretable by teachers and transferable across systems. But using these summaries effectively requires a principled way to measure their quality. We introduce Learner Insight Tracing (LIT), a framework for generating short natural-language insights that describe what a student understands and where they are struggling, and for evaluating them zero-shot. We evaluate insights by their ability to predict future student work, using contrastive prediction to compare unstructured future work without relying on exact string matching over code or mathematical reasoning. Our best method, recurrent structured generation, outperforms many baselines and preserves much of the predictive signal of the full student history while reducing representation size by more than an order of magnitude. We evaluate across 2,240 students on nine assignments spanning three courses, including one open-source dataset for reproducibility. We also deploy LIT in a large online programming course, surfacing insights for 5,449 students to 451 volunteer teachers. We release all prompts and code.
\end{abstract}

\begin{figure*}[t]
    \centering
    \includegraphics[width=\textwidth]{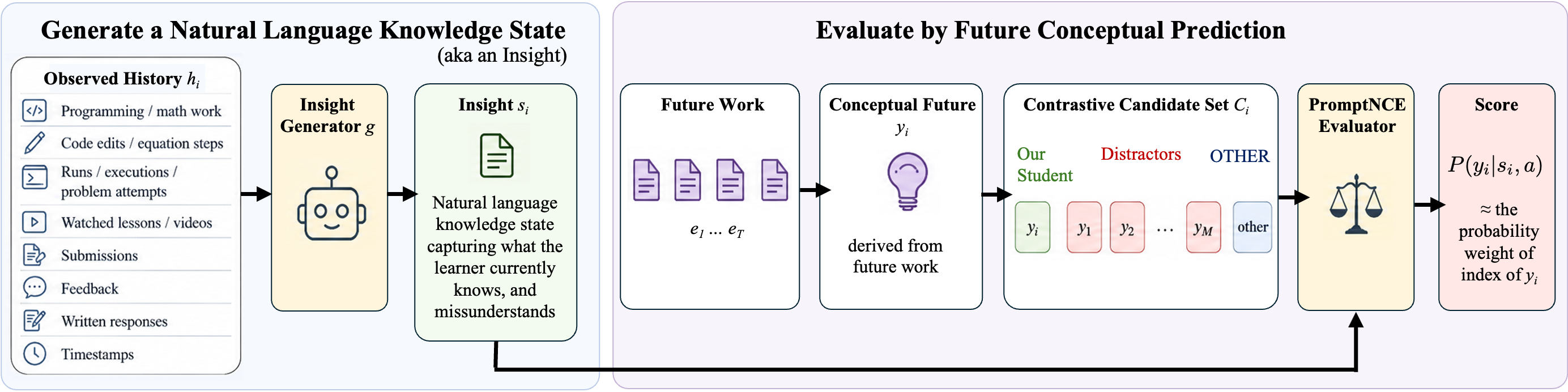}
    \caption{Overview of Learner Insight Tracing (LIT). On the left, an Insight generator \(g\) reads a student's observed history \(h_i\) (code edits, lessons, and written work) and writes a short natural language Insight \(s_i\). On the right, we evaluate that Insight by prediction. The student's first \(T\) minutes of work on a new assignment are summarized into a conceptual future \(y_i\), which is shuffled with futures from other students on the same assignment and an OTHER option. The PromptNCE evaluator reads the Insight and assigns a probability to each candidate, and the score is the probability given to the student's true future.}
    \label{fig:hero}
\end{figure*}

\section{Introduction}

Understanding students, often called ``Noticing,'' is at the heart of all tasks in education \citep{jacobs2010professional,vanes2002learning}. It refers to a teacher's ability to understand a student's work, identify what the student knows, and recognize where they are struggling. Noticing underlies many central tasks in teaching, including assessing student work, deciding when to intervene, selecting the right next piece of content, and understanding how a student is progressing \citep{black1998assessment,butler1995feedback,jacobs2010professional}. Authentically automating parts of this process has long been a grand challenge in education research \citep{woolf2013ai}. Decades of work in student modeling have made significant progress toward this goal \citep{corbett1994knowledge,piech2015deep,shen2024survey}, but existing approaches still face several barriers. Real student work is often unstructured, making it difficult to use as model input \citep{piech2015learning,liu-etal-2022-open}. Many educational datasets are small, making methods that require large-scale model training less effective than simpler models \citep{gervet2020when}. And many systems represent student state using latent vectors or fixed concept estimates, which are difficult for teachers to inspect \citep{lu2023interpreting,berthon2025language} and tied to the platform and model that produced them.

Large language models open a new path through all three of these barriers at once. Because LLMs can process rich, free-form text (e.g., code, written reasoning, error messages, activity logs), they can ingest student work without requiring it to be pre-structured. Because they operate zero-shot, they do not require large labeled datasets for every course. And because their outputs are natural language, they can produce representations that are directly readable by teachers and transferable across platforms without depending on a particular model architecture.

Prediction offers a natural test of how well we understand a student. A teacher who knows a student well can anticipate the bug they are likely to write, the concept that will confuse them, and the hint that will help. Knowledge tracing has relied on this test for decades, scoring a student model by how well it predicts the student's next response \citep{corbett1994knowledge,piech2015deep}. Language models are built on the same principle. They are trained to predict the next token, and they acquire many of their capabilities from that objective \citep{radford2019language,deletang2024language}. We apply this test to natural language descriptions of students. A description that captures what a student knows and where they struggle should make that student's future work easier to predict.

In this work, we present Learner Insight Tracing (LIT), a framework for generating and evaluating short natural-language summaries of student work that we call ``Insights.'' An Insight is a knowledge state expressed in plain language that summarizes what a student appears to understand, where they are struggling, and what misconceptions are likely to affect their future work. We generate Insights with LLMs and evaluate them using a zero-shot contrastive procedure, asking whether an Insight identifies a student's future conceptual trajectory among plausible alternatives from other students working on the same task. This evaluation method requires no fine-tuning and no labeled data.

\noindent\textbf{Main Contributions:}
\begin{enumerate}[leftmargin=*,topsep=3pt,itemsep=2pt,parsep=0pt]
\item We introduce a predictive evaluation for natural language knowledge states. The target is the work a student produces next rather than a correctness label, and PromptNCE \citep{woodrow2026promptncepointwisemutualinformation} scores a knowledge state by how well it identifies that work among distractors, with no training and no labeled data.
\item We compare over a dozen Insight generators across 2,240 students, nine assignments, and three courses, including one open source dataset. Each recurrent generator improves over the same generator without recurrence, though by small margins, and our best method, Recurrent Rubric-Based generation, reduces history size by more than an order of magnitude while recovering much of the predictive signal of the full history.
\item We deploy Insights for 5,449 students to their 451 volunteer teachers in an online course and explore what makes an Insight \emph{useful} in addition to predictive.
\item We release all code and prompts at \url{https://github.com/juliettewoodrow/learner-insight-tracing}.
\end{enumerate}

\section{Background and Related Work}

Across student modeling and personalization, a central problem is how to compress a person's interaction history into a representation that supports prediction of future behavior. We study this problem for open-ended programming and math reasoning histories, focusing on natural-language summaries as inspectable learner states whose value can be measured by their information about future code.

Knowledge tracing aims to infer a student's latent knowledge state from a history of interactions and use that state to predict future performance. Early work modeled student knowledge as skill-level latent mastery, as in Bayesian Knowledge Tracing, while later neural approaches represented student state with recurrent hidden states, memory networks, and attention-based sequence models \citep{corbett1994knowledge,piech2015deep,zhang2017dynamic,pandey2019self,ghosh2020context,shen2024survey}. Recent work has begun to incorporate large language models into knowledge tracing, either by formatting student histories as text, using LLMs to augment sparse student histories, or aligning LLMs with KT-style prediction tasks \citep{norris2025next,wang2025llmkt,kim2024not,scarlatos2024exploring}. We inherit the central KT goal of predicting future student behavior, but differ in the form of the student state: rather than using binary mastery, opaque hidden states, or fixed concept vectors, we represent student state as a natural-language summary of open-ended programming history.

Our setting is closest to work on open-ended knowledge tracing and programming-trace modeling, where the prediction target is richer than binary correctness. Open-ended Knowledge Tracing predicts student code directly, extending KT from correctness labels to free-form programming responses \citep{liu-etal-2022-open}. TIKTOC further incorporates test-case outcomes for open-ended coding tasks, while KCGen-KT uses LLM-generated knowledge components to support interpretable KT over coding problems \citep{duan2024test,duan2025automated}. Other work models student programming behavior through large-scale program traces, code-edit embeddings, error labels, or student-like code generation \citep{ross2025modeling,heickal2025learning,shaka-etal-2024-error,miroyan2025parastudent}. These systems generally predict code, tests, errors, edits, or discrete knowledge components directly. In contrast, our intermediate object is an inspectable text representation of the learner, and we evaluate that representation by whether it preserves information about future code.

A separate line of work studies interpretable intermediate representations. Concept bottleneck models require predictions to pass through human-interpretable concepts, and explanation bottleneck models extend this idea to textual rationales \citep{koh2020concept,yamaguchi2024toward}. In education, interpretable KT has often used concept-level mastery slots, as in memory-based KT, or LLM-generated explanations alongside predictions \citep{zhang2017dynamic,li2024explainable}. The closest recent work is Language Bottleneck Models and CIKT, which use natural language to represent student knowledge state before predicting future performance \citep{berthon2025language,li2025cikt}. Our work follows this broader bottleneck view, but shifts the setting to longitudinal CS1 programming histories with future open-ended code targets. This distinction matters because programming traces contain evolving attempts, syntax errors, partial strategies, and misconceptions that are difficult to capture with a small set of fixed concepts.

We evaluate summaries using contrastive prediction: given a summary and several candidate futures, a model must identify which future belongs to the same student. This connects our evaluation to contrastive representation learning, where InfoNCE-style objectives estimate how much information one representation preserves about another variable \citep{oord2018representation}. PromptNCE \citep{woodrow2026promptncepointwisemutualinformation} extends this idea to LLM-based contrastive prompting, enabling estimation of pointwise mutual information without training a task-specific classifier. The work demonstrated the feasibility of contrastive summary evaluation through a proof-of-concept study comparing expert-written and generic learner summaries for 100 students. We build on this framework to evaluate LLM-generated learner summaries, compare summary generation strategies, and conduct a preliminary study of their use in the classroom.

\section{Learner Insight Tracing}

We pose the challenge of generating \emph{Natural-Language Knowledge States}, which we also refer to as \emph{Insights}, for learning environments in which students produce open-ended work such as programming assignments, mathematical reasoning, and essays. An Insight is a compact natural-language description of a student's inferred understanding, misconceptions, and likely future difficulties derived from observable learning behavior. Unlike latent embeddings, Insights are directly interpretable by teachers and can transfer across platforms and downstream systems without requiring access to a specific model architecture or training procedure.

For each student \(i\), let \(h_i\) denote the observable learning history available before a target point in time. In programming environments, \(h_i\) may include code edits, submissions, execution outputs, error messages, timestamps, lesson interactions, feedback, and written responses. More generally, \(h_i\) may include any multimodal evidence of learning that can be represented as input to a language model. An Insight is generated by a function \(s_i = g(h_i)\), where \(s_i\) is a natural-language summary describing the student's inferred understanding and misconceptions based on their observed learning history.

\subsection{Evaluation: Predicting Student Futures}

We evaluate an Insight by its ability to predict future student behavior. This follows the central intuition underlying knowledge tracing: if a representation captures meaningful information about a student, it should help predict what that student will do next. Predicting future performance has been the standard test of a student model since the earliest work in knowledge tracing, which judges a model by how well it predicts a student's next response \citep{corbett1994knowledge,piech2015deep,gervet2020when,shen2024survey}. We keep this criterion and extend the prediction target from correctness labels to the open-ended work students actually produce. Prediction is the most direct test of whether a representation can support teaching, since every decision a teacher makes about a student (when to intervene, what to review, which problem comes next) rests on an expectation of what that student will do. We therefore treat future prediction as our primary measure of Insight quality, and we treat teacher ratings from our deployment (Section~\ref{sec:deployment}) as a secondary, complementary signal. Formally, let \(a\) denote a new assignment and let \(y_i\) denote the student's future learning behavior on that assignment. Ideally, we would score an Insight using \(P(y_i \mid s_i, a)\), where higher probability indicates that the Insight contains more information about the student's future behavior.

Traditional knowledge tracing methods typically evaluate latent states by predicting correctness labels or categorical responses. More recent approaches instead attempt to predict exact future work such as student code. In our initial experiments, however, exact code prediction often rewarded superficial stylistic regularities such as formatting conventions, commenting style, or variable naming rather than conceptual understanding. We therefore evaluate against a student's near-future conceptual trajectory rather than the exact surface form of future work. It is worth being precise about what this test shows. If an Insight predicts a student's future work well, it must contain information specific to that student, and an Insight that misdescribes the student should predict poorly. A high score does not, however, verify that every claim in the Insight is accurate. We return to this distinction in Section~\ref{sec:limitations}.

For each student \(i\), we observe a sequence of future work snapshots \(\{e_1,\ldots,e_T\}\) captured during the student's first $T$ minutes on a new unseen assignment. In programming environments these snapshots may correspond to edits, executions, or submissions; more generally they may correspond to work products recorded over time. We convert this trajectory into a future conceptual summary \(y_i\) by prompting a language model to describe the understandings and misconceptions visible across the trajectory. The prompt is included in our code release.

Directly estimating \(P(y_i \mid s_i, a)\) is difficult because future student behavior is open-ended and highly variable. Training a task-specific predictor would require labeled datasets pairing Insights with future outcomes and retraining for each educational setting. Generating futures directly from an Insight creates a second problem: evaluating similarity between generated and observed student work is fundamentally ambiguous. For example, \texttt{print(var)} and \texttt{print("var")} are highly similar under many text-based similarity metrics despite reflecting different conceptual understandings of variables and strings.

We therefore evaluate predictive utility through contrastive future identification. The key idea is that a generic Insight should assign similar probability to many students' futures because it does not contain enough student-specific information to distinguish one student from another. In contrast, a strong Insight should make the student's actual future identifiable among plausible futures produced by other students working on the same task.

\subsection{Conditional Probability with PromptNCE}

Our evaluation requires estimating \(P(y_i \mid s_i, a)\), where \(s_i\) is the student's Insight, \(a\) is a new assignment, and \(y_i\) is the student's future learning behavior. Directly eliciting this probability from a language model is difficult because the space of plausible futures is effectively open-ended. We therefore use PromptNCE \cite{woodrow2026promptncepointwisemutualinformation}, which reframes conditional prediction as a contrastive identification task.

For a focal student \(i\), we construct a candidate set
\[
C_i
=
\{y_i\}
\cup
\{y_j : j \in D_i\}
\cup
\{\mathrm{OTHER}\},\]
containing the student's true future \(y_i\), \(K\) distractor futures sampled from other students working on the same assignment and time window (we write \(D_i\) for the set of these \(K\) distractor students), and an explicit \textsc{OTHER} option representing futures outside the sampled set. The candidates are shuffled uniformly at random before evaluation. Let \(I\) denote the random variable corresponding to the index of the true future within the shuffled candidate set. The evaluator receives the Insight \(s_i\), assignment \(a\), and candidate set \(C_i\), and returns a probability distribution over candidate indices \(P(I=x \mid s_i,a,C_i)\). If \(x^*\) denotes the index corresponding to the student's true future, we score the Insight using
\[
P(y_i \mid s_i,a)
\approx
P(I=x^* \mid s_i,a,C_i).
\]

Intuitively, an Insight receives a high score when it makes the student's actual future identifiable among plausible futures from other students solving the same assignment. Because distractors are drawn from students working on the same task and within the same time window, the evaluation controls for assignment content and instead measures whether the Insight captures student-specific predictive information.

\noindent\textbf{Why does PromptNCE work?} Under the PromptNCE construction, the contrastive identification probability behaves like an approximation to the open-vocabulary conditional probability \(P(y_i \mid s_i,a)\). Suppose true futures are sampled from the conditional distribution \(P(y \mid s_i,a)\) while distractor futures are sampled independently from the marginal distribution \(P(y)\). Then the probability of selecting candidate \(x\) satisfies
\[
P(I=x \mid s_i,a,C_i)
\propto
\frac{P(c_x \mid s_i,a)}{P(c_x)},
\]
where \(c_x\) denotes the future associated with candidate \(x\). Thus, futures receive high probability when they become especially likely given the student's Insight relative to how common they are overall. Standard contrastive estimation normalizes only over the sampled candidate set, implicitly assuming that one of the listed candidates must be correct. PromptNCE instead introduces an explicit \textsc{OTHER} category so the evaluator can reserve probability mass for futures outside the sampled set. This avoids the closed-world normalization used in standard contrastive estimation and makes the resulting score behave much more like the open-vocabulary conditional probability \(P(y_i \mid s_i,a)\).

\noindent\textbf{Why not use model probabilities?}
A natural alternative is to estimate \(P(y_i \mid s_i,a)\) directly using token log probabilities from a language model. For example, one could prompt the model with a student's Insight \(s_i\) and assignment \(a\), then measure the likelihood assigned to the future conceptual summary \(y_i\). In practice, however, sequence probabilities over long natural-language generations are poorly calibrated and strongly influenced by superficial properties such as phrasing, verbosity, and lexical frequency. Prior work on PromptNCE tested this alternative directly \citep{woodrow2026promptncepointwisemutualinformation}. For 100 students in an online introductory programming course, an expert teacher wrote a short summary of each student from sequences of code attempts. Each expert summary was paired with a generic summary that could describe any student, and each scorer was asked which of the two better predicted a later code attempt by the same student that neither summary had seen. PromptNCE preferred the expert summary in \(73.5\%\) of comparisons. A token log-probability scorer computed with Meta-Llama-3.1-8B-Instruct \cite{llama3modelcard} preferred it in only \(18.4\%\), meaning it systematically favored the generic summary. This suggests that contrastive identification is better aligned with evaluating student-specific predictive information than raw sequence likelihood.

\subsection{Predicting Exact Work}

Our primary target \(y_i\) is a natural-language summary of the student's future conceptual trajectory rather than the exact code the student produces. Exact work prediction is more concrete, but in practice it often rewards stylistic regularities such as formatting or variable naming rather than conceptual understanding. We therefore evaluate conceptual summaries as the primary target and use exact future work only as a secondary metric. Using the same PromptNCE construction, we replace future summaries with raw future code snapshots or math reasoning, \(\pi_i\), and score $P(\pi_i \mid s_i,a)$. This provides a stricter but substantially noisier signal of understanding. We refer to the contrastive score under the conceptual target as the \textbf{conceptual prediction score} and under the raw work target as the \textbf{exact work prediction score}. The two targets largely agree on which generators do well. The methods that lead on conceptual prediction also lead on exact work prediction (Section~\ref{sec:results} and Appendix Table~\ref{tab:predict_code_full}), which suggests that the conceptual summary preserves the predictive content of the underlying work rather than replacing it.

\begin{table*}[!t]
\centering
\small
\setlength{\tabcolsep}{5pt}
\begin{tabular}{lcccc|cc}
\toprule
\textbf{Method}
& \makecell{\textbf{Course 1}\\ \scriptsize $n=900$\\ \scriptsize SEM $\leq 0.009$}
& \makecell{\textbf{Course 2}\\ \scriptsize $n=578$\\ \scriptsize SEM $\leq 0.013$}
& \makecell{\textbf{Course 3}\\ \scriptsize $n=762$\\ \scriptsize SEM $\leq 0.011$}
& \makecell{\textbf{Overall}\\ \scriptsize $n=2240$\\ \scriptsize SEM $\leq 0.006$}
& \makecell{\textbf{Length}\\ \scriptsize chars/student \\ - }
& \makecell{\textbf{Cost}\\  \scriptsize \$/student \\ \scriptsize SEM $\leq 0.001$} \\
\midrule
Full History
& 0.181 & 0.197 & 0.179 & 0.184 & 86,119 & -- \\
\midrule
Recurrent + Rubric Based
& 0.141 & \textbf{0.139} & 0.156 & \textbf{0.146} & 4,872 & 0.049 \\

Recurrent + HyDE
& \textbf{0.148} & 0.138 & 0.144 & 0.144 & 4,737 & 0.079 \\

Rubric Based
& 0.127 & 0.124 & \textbf{0.162} & 0.138 & 3,519 & 0.028 \\

Recurrent + Chain of Thought
& 0.122 & 0.122 & 0.145 & 0.130 & 3,458 & 0.045 \\

Calibrated Rewrite
& 0.129 & 0.128 & 0.129 & 0.129 & 952 & 0.047 \\

Chain of Thought
& 0.121 & 0.119 & 0.144 & 0.128 & 3,459 & 0.027 \\

HyDE
& 0.123 & 0.124 & 0.133 & 0.127 & 1,619 & 0.052 \\

HyDE + Calibration
& 0.124 & 0.112 & 0.139 & 0.126 & 1,494 & 0.050 \\

Expert Written Prompt
& 0.127 & 0.116 & 0.128 & 0.124 & 1,052 & 0.024 \\

Activity kNN Retrieval
& 0.109 & 0.115 & 0.110 & 0.111 & 988 & 0.025 \\

25\% of History Only
& 0.105 & 0.112 & 0.117 & 0.111 & 998 & 0.007 \\

Prior Cohort Statistics
& 0.105 & 0.112 & 0.110 & 0.108 & 994 & 0.025 \\

\midrule
Context-Free Baseline
& 0.046 & 0.041 & 0.034 & 0.041 & 42 & -- \\
\bottomrule
\end{tabular}
\caption{Conceptual prediction results for a representative subset of generators. Scores are mean PromptNCE probabilities assigned to the true future conceptual trajectory. Each course includes three target assignments. The best compressed method outperforms Expert Written Prompt under bootstrap resampling, with uncorrected $p=0.001$ and corrected $p=0.007$. SEM values are upper bounds across methods within each column.}
\label{tab:cpp_conceptual_main}
\end{table*}

\section{Generating Insights}

Each generator takes the observed history window $h_i$ and produces a natural-language knowledge state $s_i = g(h_i)$, also known as an Insight. 

\textbf{Reference methods.} Two methods define the range of 
possible predictive performance. \textit{Full History} uses the complete observed history directly as the representation without generating a summary. This estimates the predictive signal available before any compression is applied and serves as an approximate upper bound. \textit{Context-Free Baseline} returns the same generic insight for every student regardless of their history. This provides a lower bound for student-specific predictive information.

\textbf{Prompted baselines.} Our primary baseline is \textit{Expert Written Prompt}, which prompts a language model to summarize the student's history into an insight describing what the student appears to understand, misunderstand, and struggle with. We test two direct modifications. \textit{Expert Written Prompt + Assignment} adds the target assignment description to the generation prompt, testing whether knowledge of the future task helps the generator produce a more predictive insight. \textit{Expert Written Prompt + 50-Word Cap} adds the same task context but constrains the output to fifty words, testing whether a short, committed representation improves predictive utility.

\textbf{Calibration.} Calibration methods ask whether restricting the insight to well-supported claims improves predictive utility. \textit{Claim-Calibrated Generation} instructs the model to include only claims supported by the observed history during generation. \textit{Calibrated Rewrite} first generates an insight using the \textit{Expert Written Prompt} and then passes it through a second prompt that rewrites the insight to remove or hedge unsupported claims based on the strength of the evidence in the observed history. This comparison separates calibration as an integrated constraint on generation from calibration as a 
post-processing step.

\textbf{In-context learning and retrieval.} Several methods test whether examples from prior students improve insight generation. \textit{Activity kNN} retrieves prior students with similar activity 
histories and provides their histories and future outcomes as in-context examples for the generator. \textit{Prior Cohort Statistics} provides aggregate 
statistics from prior students without individual retrieved examples, isolating the value of population-level priors. \textit{Activity kNN + Prior Cohort Statistics} combines both.

We also test retrieval over inferred learner states rather than over raw activity. \textit{HyDE} first drafts an initial insight using the \textit{Expert Written Prompt}, then retrieves students from a prior course offering whose draft insights are similar in embedding space, and then revises the insight using the retrieved examples. \textit{HyDE + Calibration} adds calibration instructions to the revision step. These methods are not strictly zero-shot since they require data from prior course offerings. 

\textbf{Structured output.} \textit{Rubric-Based} generates an insight by asking the model to organize its summary around three structured categories: recent progress, current misconceptions, and likely future difficulties. \textit{Chain-of-Thought} asks the model to reason step-by-step through the history before producing a summary. 

\textbf{Recurrent insight generation.} Most non-recurrent methods generate an insight in a single pass over the full history window. This creates two practical problems. First, the window length is a hyperparameter whose optimal value may depend on the course and the data logging granularity. Second, in deployment, teachers need current summaries, but recomputing each summary from scratch is inefficient. Recurrent generators address both problems, following work on recursive and incremental summarization of long documents \citep{wu2021recursively,chang2024booookscore}. We split the observed history into chronological chunks. At each step, the generator receives the current insight and the next chunk of student activity and produces an updated insight. We evaluate recurrent variants of \textit{Rubric-Based}, \textit{Chain-of-Thought}, and \textit{HyDE}. 

To test whether recurrent methods benefit from retaining information over time or simply from seeing recent activity, we include a \textit{25\% of History Only} ablation that passes only the most recent 25\% of the 7-day history to generate a summary. This is the same chunk available at the final recurrent update, but without the accumulated insight from earlier steps. The full set of generators and their purposes is summarized in Table \ref{tab:insight-generators}.

\begin{table*}[!tp]
\centering
\small
\begin{tabular}{p{0.23\linewidth} p{0.34\linewidth} p{0.34\linewidth}}
\toprule
\textbf{Generator} & \textbf{Key idea} & \textbf{Purpose in comparison} \\
\midrule

Full History
& Uses the full observed history \(h_i\) directly as the representation, without generating a summary.
& Estimates the predictive signal available before compression. \\

Context-Free Baseline
& Returns the same generic insight for every student.
& Provides a lower bound for student-specific predictive information. \\

Expert Written Prompt
& Generates an insight from the observed history using a hand-written teacher-style prompt.
& Serves as the primary prompted LLM baseline. \\

Expert Written Prompt + Assignment
& Adds the target assignment description to the generation prompt.
& Tests whether knowing the future task improves predictive utility. \\

Expert Written Prompt + 50-Word Cap
& Adds task context and constrains the output to a short summary.
& Tests whether aggressive concision improves predictive utility. \\

Claim-Calibrated Generation
& Prompts the model to include only claims supported by the observed history during initial generation.
& Tests whether evidential calibration helps when integrated into the generation prompt. \\

Calibrated Rewrite
& First generates an insight using the Expert Written Prompt, then rewrites it with calibration instructions.
& Tests whether calibration is more effective as a post-processing step. \\

Activity kNN Retrieval
& Retrieves prior students with similar activity histories and includes their histories and future outcomes as in-context examples.
& Tests whether nearest-neighbor examples based on raw activity improve generation. \\

Prior Cohort Statistics
& Provides aggregate statistics from prior students without individual retrieved examples.
& Isolates the value of population-level priors. \\

Activity kNN + Prior Cohort Statistics
& Combines activity-based nearest-neighbor examples with aggregate cohort statistics.
& Tests whether population priors add information beyond retrieved examples. \\

HyDE
& Drafts an initial insight, retrieves similar prior students in insight-embedding space, then revises the insight using the retrieved examples.
& Tests whether retrieval over inferred learner states improves generation. \\

HyDE + Calibration
& Combines HyDE retrieval with calibration instructions during the revision step.
& Tests whether summary-space retrieval and calibration provide complementary gains. \\

Rubric Based
& Generates an insight in one call using a structured format organized around pedagogically meaningful categories.
& Tests whether structured output improves predictive utility while holding generation to a single pass. \\

Chain of Thought
& Asks the model to reason through the history before producing an insight.
& Tests whether explicit reasoning improves single-pass insight generation. \\

Recurrent + Rubric Based
& Processes the history in chronological chunks, updating a structured insight at each step.
& Tests whether recurrent updating preserves useful information from long histories. \\

Recurrent + Chain of Thought
& Processes the history recurrently while using a chain-of-thought-style generation format.
& Tests whether recurrence helps when paired with explicit reasoning. \\

Recurrent + HyDE
& Applies HyDE-style retrieval during recurrent insight generation.
& Tests whether retrieval is more useful when integrated into an evolving learner state. \\

Recurrent + Initial HyDE
& Uses HyDE retrieval only to seed the first recurrent insight state.
& Tests whether retrieval helps primarily by improving the initial recurrent state. \\

25\% of History Only
& Generates an insight from only the most recent 25\% of the 7-day history.
& Tests whether recurrent methods help because they preserve earlier information, rather than only because they emphasize recent activity. \\

\bottomrule
\end{tabular}
\caption{Insight generators compared in our experiments. The methods instantiate different hypotheses about what improves insight quality, including task context, concision, calibration, retrieval, structured output, recurrent updating, and history length.}
\label{tab:insight-generators}
\end{table*}

\section{Experimental Setup}

\subsection{Datasets}

We evaluate across three courses that span different subject matter, institution types, and student populations. \textbf{Course 1} is Code in Place \citep{piech2021code}, a large, online, introductory Python course designed for beginner programmers. \textbf{Course 2} is CS109, a probability course at Stanford University with assignments involving probabilistic modeling, inference, and mathematical reasoning. \textbf{Course 3} is from FalconCode \cite{10.1145/3545945.3569822}, an open-access CS1 dataset spanning multiple course offerings. The first two courses contain private student data and cannot be released. Each setting contributes three target assignments, for nine course-assignment buckets and 2,240 held-out students total. We reserved 50 students (not in the 2,240) per bucket for prompt development, but no reported results use these students.

\subsection{Hyperparameters and Implementation}

All insight generation and evaluation use 
\texttt{gemini-3.1-pro-preview} \cite{google2026gemini31pro} via the Gemini API with flex-tier inference. The 7-day history window and 5-minute future window were selected based on performance on the development set. Our implementation of PromptNCE uses $K{=}9$ distractors per student. For recurrent methods, we split each student's history into four chunks using event-density chunking and update the insight sequentially: $s_1 = g(\text{chunk}_1)$ and $s_i = g(s_{i-1}, \text{chunk}_i)$ for $i = 2, 3, 4$. For retrieval methods, support examples are drawn from prior course offerings, mimicking real-world deployment. The support example sets range from 99 to 
3,351 students per assignment. For HyDE, we embed Insights using \texttt{gemini-embedding-2} (768 dimensions, cosine similarity) and retrieve the top $K{=}2$ neighbors. 

\subsection{Use of Generative AI}

We used Claude and Claude Code to assist with manuscript preparation and research development, including polishing text for clarity and conciseness, generating LaTeX code for tables, assisting with the main overview figure, supporting our understanding of methods and related literature, and assisting with code development. The authors reviewed and verified all AI-assisted content and code and take full responsibility for the manuscript, analyses, and results.

\begin{figure}[t]
    \centering
    \includegraphics[width=\linewidth]{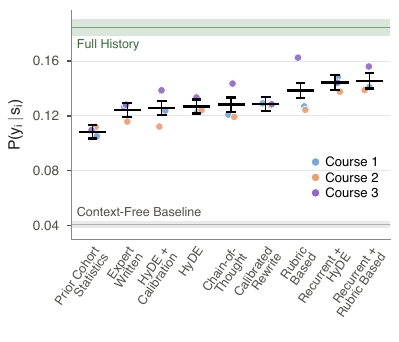}
    \caption{Conceptual prediction scores across methods and courses. Black bars show the mean PromptNCE score pooled across all students, with error bars showing standard error of the mean; colored points show the mean for each course. Recurrent structured methods score highest among compressed methods, with a small margin over the non-recurrent Rubric-Based method. Full History and the Context-Free Baseline define approximate upper and lower bounds.}
    \label{fig:misconception}
\end{figure}

\begin{figure}[t]
    \centering
    \includegraphics[width=\linewidth]{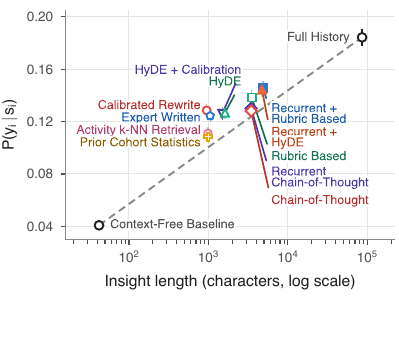}
    \caption{Conceptual prediction score as a function of representation length. Length is measured in characters per student on a log scale. Error bars are standard error of the mean. The dashed line connects the Context-Free Baseline and Full History; methods above it preserve more predictive information than this reference trend. Filled markers are recurrent methods.}
    \label{fig:length}
\end{figure}

\section{Results}
\label{sec:results}

Table \ref{tab:cpp_conceptual_main} reports average conceptual prediction scores, length, and cost for a representative subset of Insight generators. Appendix Tables \ref{tab:cpp_conceptual_scores} and \ref{tab:cpp_conceptual_length_cost} report the full conceptual results, and Appendix Table \ref{tab:predict_code_full} reports exact work prediction. Figure \ref{fig:misconception} shows conceptual prediction by method and course. Figure \ref{fig:length} shows conceptual prediction as a function of Insight length, with a dashed reference line connecting the Context-Free Baseline to Full History in log-length space.

Full History scores highest, with a mean PromptNCE score of 0.184, while the Context-Free Baseline scores 0.041. This confirms that the observed histories contain predictive signal and gives approximate upper and lower reference points for compression. Because each candidate set contains $K{+}2 = 11$ options (the true future, nine distractors, and \textsc{OTHER}), a uniform guess would assign about $0.09$ to the true future. Scores are therefore best read relative to these two reference points: Recurrent Rubric-Based ($0.146$) closes about 73\% of the gap between the Context-Free Baseline and Full History while using less than 6\% of the Full History length.

The best compressed methods recover much of the Full History signal and reduce representation size by more than an order of magnitude. Recurrent Rubric-Based reaches $0.146$ on conceptual prediction and $0.221$ on exact work prediction, while reducing the representation from $86{,}119$ characters per student to $4{,}872$ characters at a generation cost of \$0.049 per student. Recurrent + HyDE reaches a similar conceptual prediction score ($0.144$) and exact work prediction score ($0.216$). 

On conceptual prediction, recurrent updating is the most consistent advantage among compressed methods, although the margins are small. Each recurrent method improves over its non-recurrent counterpart on conceptual prediction. Recurrent Rubric-Based improves over Rubric-Based ($0.146$ vs.\ $0.138$), Recurrent + HyDE improves over HyDE ($0.144$ vs.\ $0.127$), and Recurrent Chain-of-Thought improves over Chain-of-Thought ($0.130$ vs.\ $0.128$). The bootstrap test in Table~\ref{tab:cpp_conceptual_main} compares the best method with the Expert Written Prompt. We did not test each recurrent method against its own non-recurrent counterpart, and for the Rubric-Based pair the gap is comparable to its standard error. On exact work prediction the two Rubric-Based variants are nearly tied ($0.221$ vs.\ $0.219$), and on Course 3 the non-recurrent Rubric-Based method scores slightly higher (Appendix Table~\ref{tab:cpp_conceptual_scores}). We therefore read the recurrence effect as consistent in direction but modest in size. A natural alternative explanation is that recurrent methods work because they emphasize recent activity, rather than because they preserve useful information over time. We test this with the 25\% of History Only ablation, which gives the model only the most recent 25\% of the 7-day history. This is the same raw history chunk available at the final recurrent update, but without the accumulated insight from earlier chunks. 25\% of History Only scores $0.111$ on conceptual prediction and $0.140$ on exact work prediction, far below the recurrent methods in both cases. This suggests that recurrence is not merely benefiting from recent activity and that the updated insight carries forward earlier evidence that remains predictive.

Structured output helps independently of recurrence. Rubric-Based scores $0.138$ on conceptual prediction, compared to $0.128$ for Chain-of-Thought and $0.124$ for the Expert Written Prompt. Rubric-Based also scores $0.219$ on exact work prediction, compared to $0.165$ for Chain-of-Thought and $0.149$ for the Expert Written Prompt. Asking the model to organize insights around pedagogically meaningful categories appears to preserve more predictive information than an unconstrained summary. Rubric-Based is also the cheapest competitive method in Table \ref{tab:cpp_conceptual_main}, costing \$0.028 per student, compared to \$0.049 for Recurrent Rubric-Based and \$0.079 for Recurrent + HyDE. In Figure \ref{fig:length}, Rubric-Based also lies above the dashed reference line, suggesting that its advantage is not explained only by producing a longer insight.

Calibration results are mixed. Calibrated Rewrite modestly improves over the Expert Written Prompt on conceptual prediction, $0.129$ vs. $0.124$. Claim-Calibrated Generation drops to $0.116$. This suggests calibration is more useful as post-processing than as a constraint during initial generation.

Retrieval and cohort-prior methods provide weaker gains. Activity kNN, Prior Cohort Statistics, and their combination score $0.111$, $0.108$, and $0.114$, all below the Expert Written Prompt at $0.124$. HyDE performs slightly better as a single-call method, but its main value appears when combined with recurrence, where Recurrent + HyDE reaches $0.144$.

\section{Deployment: Class Summaries from Learner Insights}
\label{sec:deployment}
We deployed Learner Insights in Code in Place \citep{piech2021code}, a large online introductory programming course. Volunteer teachers each meet weekly over Zoom with a small group of about a dozen students. Between meetings, students continue working independently, but volunteer teachers cannot observe this work directly. Each teacher received a per-student Insight for every student in their group plus a one-paragraph group summary (prompt released with our code), shown on their course homepage before the weekly meeting. We deployed insights to 451 volunteer teachers covering 5,449 students over two 
consecutive weeks. We present this deployment as preliminary evidence about usefulness. It measures teacher perceptions rather than learning outcomes, and it does not link ratings to prediction scores.

Summaries appeared in three places in the teacher's pre-meeting workflow: the course homepage, the group page, and a per-student detail page. The post-meeting debrief form re-surfaced the group summary alongside the rating items. Each insight was generated within 24 hours before the weekly meeting. Because students could continue working after generation, the per-student detail page also displayed up-to-date completion statistics read freshly at page load, so teachers could see whether a student had made additional progress since the summary was written. For students with insufficient recent activity, we bypassed the LLM and displayed a fixed message: ``Not enough progress over past 7 days for meaningful AI summary.''

We measured teacher response using two five-point Likert items asking 
whether the summary was ``a useful description of my students before 
section'' and ``an accurate description of my students before section.'' Debrief response rates were high, with 62\% of teachers responding in the first deployment week and 53\% in the second. Teachers rated the summaries above neutral on both dimensions. Usefulness ratings were $3.85 \pm 0.06$ (deployment week 1, $n{=}280$) and $3.77 \pm 0.06$ (deployment week 2, $n{=}238$). Accuracy ratings were $3.60 \pm 0.05$ (deployment week 1, $n{=}278$) and $3.69 \pm 0.06$ (deployment week 2, $n{=}236$). 

To understand what deployed insights look like in practice, we sampled six group summaries from each of four rating categories (highly useful at $\geq 4$, poorly useful at $\leq 2$, highly accurate at $\geq 4$, and poorly accurate at $\leq 2$), for 24 summaries total. We coded each on five dimensions: specificity (does it name concrete concepts or behaviors), actionability (could a teacher act on it), accuracy-claim hedging (does it scope claims appropriately), tone, and completeness. Summaries were broadly consistent in structure across rating bands. All twenty-four named specific Python concepts such as variables, type conversion, f-strings, and while-loop state. High-rated and low-rated summaries contained similar kinds of information, suggesting that this type of structural variation did not predict teacher ratings. We read this negative result as informative. If format and specificity do not separate high-rated from low-rated summaries, teacher ratings may depend more on whether the content matches what a teacher already knows about their students than on how the summary is written. Testing this directly, for example by relating each Insight's conceptual prediction score to its teacher rating, is an important next step. 

Insights surfaced behaviors volunteer 
teachers had no way to observe between meetings. Group summaries 
contained phrases like ``variables update themselves automatically like a spreadsheet,'' tracing back to a per-student note that the student ``expect[s] variables to continuously update like spreadsheet 
formulas.'' Another described a student who ``mistakenly tried to 
translate built-in Python keywords into Spanish'' (\textit{importar}, \textit{desde}). Some summaries flagged students who pasted complete solutions they found when stuck. Others tied observations directly to upcoming material. For example, one noted ``[a]s you prepare for the upcoming problem, it will be helpful to know that several students still confuse plain text with variable names.'' These are the kinds of signals that are invisible without access to intermediate student work and insights about students' progress generated in real time. 

\section{Conclusion}
Understanding a student means being able to anticipate what they will do next. This idea has guided knowledge tracing for decades, and it sits at the core of how language models themselves learn. We introduced Learner Insight Tracing, a framework for generating natural-language knowledge states and evaluating them by whether they predict future student work. Across three courses, recurrent structured Insights preserved substantial predictive signal while compressing student histories by more than an order of magnitude, and deployment results suggest that these summaries can surface information teachers do not otherwise observe. Because prediction is the criterion that knowledge tracing has long used, these results tie natural language descriptions of students to an established standard in the field. Future work should test whether predictive utility translates into better teacher decisions and student outcomes, evaluate longer prediction horizons, and validate the approach across additional models, courses, and learning environments.

\section{Limitations}
\label{sec:limitations}

All insight generation and evaluation use a single frontier model (Gemini 3.1 Pro Preview). Results may not generalize to other frontier or open-source models. Because the same model both generates and scores Insights, the evaluator may also favor phrasing it tends to produce itself, which could inflate scores independently of student-specific content. Replicating the evaluation with a different evaluator model on the open FalconCode data would be a direct test of this concern, which we leave to future work. All courses and student histories are in English. Two of the three datasets contain private student data and cannot be released, limiting reproducibility to the FalconCode course. Retrieval-based methods (HyDE, Activity kNN) require data from a prior course offering and are not fully zero-shot, though they do not require training a model. Our evaluation measures predictive utility at a fixed 5-minute horizon; whether insights that score well here also predict student behavior over longer time horizons is an open question. Finally, we do not compare against standard knowledge tracing models. These models predict correctness labels and do not produce a score on open-ended future work that is comparable to ours. Comparing LIT with them on a shared correctness target is a natural extension.

A high conceptual prediction score indicates that an insight captures student-specific information, but does not guarantee that the insight is accurate, actionable, or useful to a teacher in practice. Our deployment provides initial evidence that teachers find the summaries useful, but it was conducted in a single course and the relationship between predictive utility and teacher-perceived quality remains an open question. Measuring descriptive accuracy directly, for example by having experts check each claim in an Insight against the student's work, would complement the predictive evaluation we report here.

\section*{Acknowledgments}
We would like to sincerely thank the Carina Foundation for making this research possible. We also thank the entire Code in Place team. This work was supported in part by Google through the Gemini Academic Program, which provided Google Cloud credits for access to Gemini models. 

\bibliography{references}

\begin{thebibliography}{40}
\providecommand{\natexlab}[1]{#1}

\bibitem[{{AI@Meta}(2024)}]{llama3modelcard}
{AI@Meta}. 2024.
\newblock \href
  {https://github.com/meta-llama/llama-models/blob/main/models/llama3_1/MODEL_CARD.md}
  {Llama 3.1 model card}.

\bibitem[{Berthon and van~der Schaar(2025)}]{berthon2025language}
Antonin Berthon and Mihaela van~der Schaar. 2025.
\newblock \href {https://doi.org/10.48550/arXiv.2506.16982} {Language
  bottleneck models for qualitative knowledge state modeling}.
\newblock \emph{Preprint}, arXiv:2506.16982.

\bibitem[{Black and Wiliam(1998)}]{black1998assessment}
Paul Black and Dylan Wiliam. 1998.
\newblock \href {https://doi.org/10.1080/0969595980050102} {Assessment and
  classroom learning}.
\newblock \emph{Assessment in Education: Principles, Policy \& Practice},
  5(1):7--74.

\bibitem[{Butler and Winne(1995)}]{butler1995feedback}
Deborah~L. Butler and Philip~H. Winne. 1995.
\newblock \href {https://doi.org/10.3102/00346543065003245} {Feedback and
  self-regulated learning: A theoretical synthesis}.
\newblock \emph{Review of Educational Research}, 65(3):245--281.

\bibitem[{Chang et~al.(2024)Chang, Lo, Goyal, and Iyyer}]{chang2024booookscore}
Yapei Chang, Kyle Lo, Tanya Goyal, and Mohit Iyyer. 2024.
\newblock {BooookScore}: A systematic exploration of book-length summarization
  in the era of {LLMs}.
\newblock In \emph{The Twelfth International Conference on Learning
  Representations}.

\bibitem[{Corbett and Anderson(1994)}]{corbett1994knowledge}
Albert~T. Corbett and John~R. Anderson. 1994.
\newblock \href {https://doi.org/10.1007/BF01099821} {Knowledge tracing:
  Modeling the acquisition of procedural knowledge}.
\newblock \emph{User Modeling and User-Adapted Interaction}, 4:253--278.

\bibitem[{de~Freitas et~al.(2023)de~Freitas, Coffman, de~Freitas, Wilson, and
  Weingart}]{10.1145/3545945.3569822}
Adrian de~Freitas, Joel Coffman, Michelle de~Freitas, Justin Wilson, and Troy
  Weingart. 2023.
\newblock \href {https://doi.org/10.1145/3545945.3569822} {{FalconCode}: A
  multiyear dataset of {Python} code samples from an introductory computer
  science course}.
\newblock In \emph{Proceedings of the 54th {ACM} Technical Symposium on
  Computer Science Education V. 1}, SIGCSE 2023, page 938–944, New York, NY,
  USA. Association for Computing Machinery.

\bibitem[{Del{\'e}tang et~al.(2024)Del{\'e}tang, Ruoss, Duquenne, Catt,
  Genewein, Mattern, Grau-Moya, Wenliang, Aitchison, Orseau, Hutter, and
  Veness}]{deletang2024language}
Gr{\'e}goire Del{\'e}tang, Anian Ruoss, Paul-Ambroise Duquenne, Elliot Catt,
  Tim Genewein, Christopher Mattern, Jordi Grau-Moya, Li~Kevin Wenliang,
  Matthew Aitchison, Laurent Orseau, Marcus Hutter, and Joel Veness. 2024.
\newblock \href {https://doi.org/10.48550/arXiv.2309.10668} {Language modeling
  is compression}.
\newblock In \emph{International Conference on Learning Representations}.

\bibitem[{Duan et~al.(2024)Duan, Fernandez, Hicks, and Lan}]{duan2024test}
Zhangqi Duan, Nigel Fernandez, Alexander Hicks, and Andrew Lan. 2024.
\newblock \href {https://doi.org/10.48550/arXiv.2410.10829} {Test case-informed
  knowledge tracing for open-ended coding tasks}.
\newblock \emph{Preprint}, arXiv:2410.10829.

\bibitem[{Duan et~al.(2025)Duan, Fernandez, Lekshmi~Narayanan, Hassany,
  de~Alencar, Brusilovsky, Akram, and Lan}]{duan2025automated}
Zhangqi Duan, Nigel Fernandez, Arun~Balajiee Lekshmi~Narayanan, Mohammad
  Hassany, Rafaella~Sampaio de~Alencar, Peter Brusilovsky, Bita Akram, and
  Andrew Lan. 2025.
\newblock \href {https://doi.org/10.48550/arXiv.2502.18632} {Automated
  knowledge component generation for interpretable knowledge tracing in coding
  problems}.
\newblock \emph{Preprint}, arXiv:2502.18632.

\bibitem[{Gervet et~al.(2020)Gervet, Koedinger, Schneider, and
  Mitchell}]{gervet2020when}
Theophile Gervet, Ken Koedinger, Jeff Schneider, and Tom Mitchell. 2020.
\newblock \href {https://doi.org/10.5281/zenodo.4143614} {When is deep learning
  the best approach to knowledge tracing?}
\newblock \emph{Journal of Educational Data Mining}, 12(3):31--54.

\bibitem[{Ghosh et~al.(2020)Ghosh, Heffernan, and Lan}]{ghosh2020context}
Aritra Ghosh, Neil Heffernan, and Andrew~S. Lan. 2020.
\newblock \href {https://doi.org/10.1145/3394486.3403282} {Context-aware
  attentive knowledge tracing}.
\newblock In \emph{Proceedings of the 26th {ACM} {SIGKDD} International
  Conference on Knowledge Discovery and Data Mining}, pages 2330--2339.

\bibitem[{{Google}(2026)}]{google2026gemini31pro}
{Google}. 2026.
\newblock {Gemini 3.1 Pro Preview}.
\newblock
  \url{https://ai.google.dev/gemini-api/docs/models/gemini-3.1-pro-preview}.

\bibitem[{Heickal and Lan(2025)}]{heickal2025learning}
Hasnain Heickal and Andrew Lan. 2025.
\newblock \href {https://doi.org/10.48550/arXiv.2502.19407} {Learning code-edit
  embedding to model student debugging behavior}.
\newblock \emph{Preprint}, arXiv:2502.19407.

\bibitem[{Jacobs et~al.(2010)Jacobs, Lamb, and
  Philipp}]{jacobs2010professional}
Victoria~R. Jacobs, Lisa L.~C. Lamb, and Randolph~A. Philipp. 2010.
\newblock \href {https://doi.org/10.5951/jresematheduc.41.2.0169} {Professional
  noticing of children's mathematical thinking}.
\newblock \emph{Journal for Research in Mathematics Education}, 41(2):169--202.

\bibitem[{Kim et~al.(2024)Kim, Chu, Wong, and Yi}]{kim2024not}
JongWoo Kim, SeongYeub Chu, Bryan Wong, and Mun Yi. 2024.
\newblock \href {https://doi.org/10.48550/arXiv.2410.12872} {Not all options
  are created equal: Textual option weighting for token-efficient {LLM}-based
  knowledge tracing}.
\newblock \emph{Preprint}, arXiv:2410.12872.

\bibitem[{Koh et~al.(2020)Koh, Nguyen, Tang, Mussmann, Pierson, Kim, and
  Liang}]{koh2020concept}
Pang~Wei Koh, Thao Nguyen, Yew~Siang Tang, Stephen Mussmann, Emma Pierson, Been
  Kim, and Percy Liang. 2020.
\newblock \href {https://doi.org/10.48550/arXiv.2007.04612} {Concept bottleneck
  models}.
\newblock In \emph{Proceedings of the 37th International Conference on Machine
  Learning}, pages 5338--5348.

\bibitem[{Li et~al.(2024)Li, Yu, Ouyang, Liu, Rong, Li, and
  Xiong}]{li2024explainable}
Haoxuan Li, Jifan Yu, Yuanxin Ouyang, Zhuang Liu, Wenge Rong, Juanzi Li, and
  Zhang Xiong. 2024.
\newblock \href {https://doi.org/10.48550/arXiv.2405.14391} {Explainable
  few-shot knowledge tracing}.
\newblock \emph{Preprint}, arXiv:2405.14391.

\bibitem[{Li et~al.(2025)Li, Wu, Wang, and Zhang}]{li2025cikt}
Runze Li, Siyu Wu, Jun Wang, and Wei Zhang. 2025.
\newblock \href {https://doi.org/10.48550/arXiv.2505.17705} {{CIKT}: A
  collaborative and iterative knowledge tracing framework with large language
  models}.
\newblock \emph{Preprint}, arXiv:2505.17705.

\bibitem[{Liu et~al.(2022)Liu, Wang, Baraniuk, and Lan}]{liu-etal-2022-open}
Naiming Liu, Zichao Wang, Richard Baraniuk, and Andrew Lan. 2022.
\newblock \href {https://doi.org/10.18653/v1/2022.emnlp-main.254} {Open-ended
  knowledge tracing for computer science education}.
\newblock In \emph{Proceedings of the 2022 Conference on Empirical Methods in
  Natural Language Processing}, pages 3849--3862, Abu Dhabi, United Arab
  Emirates. Association for Computational Linguistics.

\bibitem[{Lu et~al.(2023)Lu, Wang, Chen, Meng, and Yu}]{lu2023interpreting}
Yu~Lu, Deliang Wang, Penghe Chen, Qinggang Meng, and Shengquan Yu. 2023.
\newblock \href {https://doi.org/10.1007/s40593-022-00297-z} {Interpreting deep
  learning models for knowledge tracing}.
\newblock \emph{International Journal of Artificial Intelligence in Education},
  33:519--542.

\bibitem[{Niousha et~al.(2026)Niousha, Miroyan, O'Neill, Gonzalez, Ranade,
  DeNero, and Norouzi}]{miroyan2025parastudent}
Rose Niousha, Mihran Miroyan, Abigail O'Neill, Joseph~E. Gonzalez, Gireeja
  Ranade, John DeNero, and Narges Norouzi. 2026.
\newblock \href {https://doi.org/10.48550/arXiv.2507.12674} {{ParaStudent}:
  Closing the {Sim2Real} gap in user simulators for {AI} tutor evaluation}.
\newblock In \emph{Proceedings of the 2026 Conference on Empirical Methods in
  Natural Language Processing ({EMNLP})}, pages 56493--56511. Association for
  Computational Linguistics.

\bibitem[{Norris et~al.(2025)Norris, Gal, and Bulathwela}]{norris2025next}
Max Norris, Kobi Gal, and Sahan Bulathwela. 2025.
\newblock \href {https://doi.org/10.48550/arXiv.2511.02599} {Next token
  knowledge tracing: Exploiting pretrained {LLM} representations to decode
  student behaviour}.
\newblock \emph{Preprint}, arXiv:2511.02599.

\bibitem[{Pandey and Karypis(2019)}]{pandey2019self}
Shalini Pandey and George Karypis. 2019.
\newblock \href {https://doi.org/10.48550/arXiv.1907.06837} {A self-attentive
  model for knowledge tracing}.
\newblock In \emph{Proceedings of the 12th International Conference on
  Educational Data Mining}.

\bibitem[{Piech et~al.(2015{\natexlab{a}})Piech, Huang, Nguyen, Phulsuksombati,
  Sahami, and Guibas}]{piech2015learning}
Chris Piech, Jonathan Huang, Andy Nguyen, Mike Phulsuksombati, Mehran Sahami,
  and Leonidas Guibas. 2015{\natexlab{a}}.
\newblock Learning program embeddings to propagate feedback on student code.
\newblock In \emph{Proceedings of the 32nd International Conference on Machine
  Learning}, volume~37 of \emph{Proceedings of Machine Learning Research},
  pages 1093--1102.

\bibitem[{Piech et~al.(2015{\natexlab{b}})Piech, Spencer, Huang, Ganguli,
  Sahami, Guibas, and Sohl-Dickstein}]{piech2015deep}
Chris Piech, Jonathan Spencer, Jonathan Huang, Surya Ganguli, Mehran Sahami,
  Leonidas Guibas, and Jascha Sohl-Dickstein. 2015{\natexlab{b}}.
\newblock \href {https://doi.org/10.48550/arXiv.1506.05908} {Deep knowledge
  tracing}.
\newblock \emph{Preprint}, arXiv:1506.05908.

\bibitem[{Piech et~al.(2021)Piech, Malik, Jue, and Sahami}]{piech2021code}
Christopher Piech, Ali Malik, Kylie Jue, and Mehran Sahami. 2021.
\newblock \href {https://doi.org/10.1145/3408877.3432562} {{Code in Place}:
  Online section leading for scalable human-centered learning}.
\newblock In \emph{Proceedings of the 52nd {ACM} Technical Symposium on
  Computer Science Education}, pages 973--979.

\bibitem[{Radford et~al.(2019)Radford, Wu, Child, Luan, Amodei, and
  Sutskever}]{radford2019language}
Alec Radford, Jeffrey Wu, Rewon Child, David Luan, Dario Amodei, and Ilya
  Sutskever. 2019.
\newblock \href
  {https://cdn.openai.com/better-language-models/language_models_are_unsupervised_multitask_learners.pdf}
  {Language models are unsupervised multitask learners}.
\newblock Technical report, OpenAI.

\bibitem[{Ross et~al.(2025)Ross, Srivastava, Blanchard, and
  Andreas}]{ross2025modeling}
Alexis Ross, Megha Srivastava, Jeremiah Blanchard, and Jacob Andreas. 2025.
\newblock \href {https://doi.org/10.48550/arXiv.2510.05056} {Modeling student
  learning with 3.8 million program traces}.
\newblock \emph{Preprint}, arXiv:2510.05056.

\bibitem[{Scarlatos et~al.(2024)Scarlatos, Baker, and
  Lan}]{scarlatos2024exploring}
Alexander Scarlatos, Ryan~S. Baker, and Andrew Lan. 2024.
\newblock \href {https://doi.org/10.48550/arXiv.2409.16490} {Exploring
  knowledge tracing in tutor-student dialogues using {LLMs}}.
\newblock \emph{Preprint}, arXiv:2409.16490.

\bibitem[{Shaka et~al.(2024)Shaka, Carraro, and Brown}]{shaka-etal-2024-error}
Martha Shaka, Diego Carraro, and Kenneth Brown. 2024.
\newblock \href {https://doi.org/10.18653/v1/2024.bea-1.27} {Error tracing in
  programming: A path to personalised feedback}.
\newblock In \emph{Proceedings of the 19th Workshop on Innovative Use of {NLP}
  for Building Educational Applications ({BEA} 2024)}, pages 330--342, Mexico
  City, Mexico. Association for Computational Linguistics.

\bibitem[{Shen et~al.(2024)Shen, Liu, Huang, Zheng, Yin, Wang, and
  Chen}]{shen2024survey}
Shuanghong Shen, Qi~Liu, Zhenya Huang, Yonghe Zheng, Minghao Yin, Minjuan Wang,
  and Enhong Chen. 2024.
\newblock \href {https://doi.org/10.1109/TLT.2024.3383325} {A survey of
  knowledge tracing: Models, variants, and applications}.
\newblock \emph{IEEE Transactions on Learning Technologies}, 17:1898--1919.

\bibitem[{van~den Oord et~al.(2018)van~den Oord, Li, and
  Vinyals}]{oord2018representation}
Aaron van~den Oord, Yazhe Li, and Oriol Vinyals. 2018.
\newblock \href {https://doi.org/10.48550/arXiv.1807.03748} {Representation
  learning with contrastive predictive coding}.
\newblock In \emph{{NeurIPS} Workshop on Relational Representation Learning}.

\bibitem[{van Es and Sherin(2002)}]{vanes2002learning}
Elizabeth~A. van Es and Miriam~Gamoran Sherin. 2002.
\newblock Learning to notice: Scaffolding new teachers' interpretations of
  classroom interactions.
\newblock \emph{Journal of Technology and Teacher Education}, 10(4):571--596.

\bibitem[{Wang et~al.(2025)Wang, Zhou, Chen, Zhang, Jiang, Zhou, Bai, and
  He}]{wang2025llmkt}
Ziwei Wang, Jie Zhou, Qin Chen, Min Zhang, Bo~Jiang, Aimin Zhou, Qinchun Bai,
  and Liang He. 2025.
\newblock \href {https://doi.org/10.48550/arXiv.2502.02945} {{LLM-KT}: Aligning
  large language models with knowledge tracing using a plug-and-play
  instruction}.
\newblock \emph{Preprint}, arXiv:2502.02945.

\bibitem[{Woodrow and
  Piech(2026)}]{woodrow2026promptncepointwisemutualinformation}
Juliette Woodrow and Chris Piech. 2026.
\newblock \href {https://doi.org/10.48550/arXiv.2605.21776} {{PromptNCE}:
  Conditional probabilities and {PMI} using only {LLMs} and contrastive
  estimation prompts}.
\newblock In \emph{Conference on Language Modeling ({COLM})}.

\bibitem[{Woolf et~al.(2013)Woolf, Lane, Chaudhri, and Kolodner}]{woolf2013ai}
Beverly~Park Woolf, H.~Chad Lane, Vinay~K. Chaudhri, and Janet~L. Kolodner.
  2013.
\newblock \href {https://doi.org/10.1609/aimag.v34i4.2490} {{AI} grand
  challenges for education}.
\newblock \emph{AI Magazine}, 34(4):66--84.

\bibitem[{Wu et~al.(2021)Wu, Ouyang, Ziegler, Stiennon, Lowe, Leike, and
  Christiano}]{wu2021recursively}
Jeff Wu, Long Ouyang, Daniel~M. Ziegler, Nisan Stiennon, Ryan Lowe, Jan Leike,
  and Paul Christiano. 2021.
\newblock \href {https://doi.org/10.48550/arXiv.2109.10862} {Recursively
  summarizing books with human feedback}.
\newblock \emph{Preprint}, arXiv:2109.10862.

\bibitem[{Yamaguchi and Nishida(2024)}]{yamaguchi2024toward}
Shin'ya Yamaguchi and Kosuke Nishida. 2024.
\newblock \href {https://openreview.net/forum?id=A0HYedLaqZ} {Toward
  explanation bottleneck models}.
\newblock In \emph{{MINT} Workshop at {NeurIPS} 2024}.

\bibitem[{Zhang et~al.(2017)Zhang, Shi, King, and Yeung}]{zhang2017dynamic}
Jiani Zhang, Xingjian Shi, Irwin King, and Dit-Yan Yeung. 2017.
\newblock \href {https://doi.org/10.1145/3038912.3052580} {Dynamic key-value
  memory networks for knowledge tracing}.
\newblock In \emph{Proceedings of the 26th International Conference on {World
  Wide Web}}, pages 765--774.

\end{thebibliography}

\clearpage
\onecolumn
\makeatletter\setlength{\@fptop}{0pt}\makeatother 
\appendix

\section{Full Results}
\label{app:full-results}

Tables~\ref{tab:cpp_conceptual_scores}, \ref{tab:cpp_conceptual_length_cost}, and \ref{tab:predict_code_full} report the full conceptual prediction, length and cost, and exact-work prediction results for every generator.

\begin{table}[!ht]
\centering
\footnotesize
\setlength{\tabcolsep}{6pt}
\begin{tabular}{lcccc}
\toprule
\textbf{Method} & \textbf{Course 1} & \textbf{Course 2} & \textbf{Course 3 (Public)} & \textbf{Overall} \\
\midrule
Full History & 0.181\,$\pm$\,0.009 & 0.197\,$\pm$\,0.013 & 0.179\,$\pm$\,0.011 & 0.184\,$\pm$\,0.006 \\

Recurrent + Rubric Based & 0.141\,$\pm$\,0.008 & \textbf{0.139\,$\pm$\,0.011} & 0.156\,$\pm$\,0.010 & \textbf{0.146\,$\pm$\,0.006} \\

Recurrent + HyDE & \textbf{0.148\,$\pm$\,0.009} & 0.138\,$\pm$\,0.011 & 0.144\,$\pm$\,0.010 & 0.144\,$\pm$\,0.006 \\

Recurrent + Initial HyDE & 0.146\,$\pm$\,0.009 & 0.134\,$\pm$\,0.011 & 0.149\,$\pm$\,0.010 & 0.144\,$\pm$\,0.006 \\

Rubric Based & 0.127\,$\pm$\,0.008 & 0.124\,$\pm$\,0.010 & \textbf{0.162\,$\pm$\,0.011} & 0.138\,$\pm$\,0.005 \\

Recurrent + Chain of Thought & 0.122\,$\pm$\,0.008 & 0.122\,$\pm$\,0.010 & 0.145\,$\pm$\,0.010 & 0.130\,$\pm$\,0.005 \\

Calibrated Rewrite & 0.129\,$\pm$\,0.008 & 0.128\,$\pm$\,0.010 & 0.129\,$\pm$\,0.009 & 0.129\,$\pm$\,0.005 \\

Chain of Thought & 0.121\,$\pm$\,0.008 & 0.119\,$\pm$\,0.010 & 0.144\,$\pm$\,0.010 & 0.128\,$\pm$\,0.005 \\

HyDE & 0.123\,$\pm$\,0.008 & 0.124\,$\pm$\,0.010 & 0.133\,$\pm$\,0.009 & 0.127\,$\pm$\,0.005 \\

HyDE + Calibration & 0.124\,$\pm$\,0.008 & 0.112\,$\pm$\,0.009 & 0.139\,$\pm$\,0.009 & 0.126\,$\pm$\,0.005 \\

Expert Written Prompt & 0.127\,$\pm$\,0.008 & 0.116\,$\pm$\,0.009 & 0.128\,$\pm$\,0.009 & 0.124\,$\pm$\,0.005 \\

Claim-Calibrated Generation & 0.120\,$\pm$\,0.008 & 0.111\,$\pm$\,0.009 & 0.116\,$\pm$\,0.008 & 0.116\,$\pm$\,0.005 \\

Activity kNN + Prior Cohort Statistics & 0.112\,$\pm$\,0.008 & 0.118\,$\pm$\,0.010 & 0.114\,$\pm$\,0.009 & 0.114\,$\pm$\,0.005 \\

Activity kNN Retrieval & 0.109\,$\pm$\,0.008 & 0.115\,$\pm$\,0.010 & 0.110\,$\pm$\,0.009 & 0.111\,$\pm$\,0.005 \\

25\% of History Only & 0.105\,$\pm$\,0.007 & 0.112\,$\pm$\,0.009 & 0.117\,$\pm$\,0.009 & 0.111\,$\pm$\,0.005 \\

Expert Written Prompt + Assignment & 0.104\,$\pm$\,0.007 & 0.114\,$\pm$\,0.010 & 0.115\,$\pm$\,0.009 & 0.110\,$\pm$\,0.005 \\

Prior Cohort Statistics & 0.105\,$\pm$\,0.007 & 0.112\,$\pm$\,0.010 & 0.110\,$\pm$\,0.009 & 0.108\,$\pm$\,0.005 \\

Expert Written Prompt + 50-Word Cap & 0.074\,$\pm$\,0.007 & 0.103\,$\pm$\,0.009 & 0.101\,$\pm$\,0.008 & 0.091\,$\pm$\,0.004 \\

Context-Free Baseline & 0.046\,$\pm$\,0.004 & 0.041\,$\pm$\,0.005 & 0.034\,$\pm$\,0.004 & 0.041\,$\pm$\,0.002 \\
\bottomrule
\end{tabular}
\caption{Full conceptual prediction results for all methods. Values are mean $\pm$ SEM across students. Each course includes three target assignments.}
\label{tab:cpp_conceptual_scores}
\end{table}

\begin{table}[!ht]
\centering
\footnotesize
\setlength{\tabcolsep}{6pt}
\begin{tabular}{lcc}
\toprule
\textbf{Method} & \textbf{Length} & \textbf{Cost} \\
\midrule
Full History                            & 86,119\,$\pm$\,2,060 & -- \\
Recurrent + Rubric Based                & 4,872\,$\pm$\,33     & 0.049\,$\pm$\,0.001 \\
Recurrent + HyDE                        & 4,737\,$\pm$\,28     & 0.079\,$\pm$\,0.001 \\
Recurrent + Initial HyDE                & 4,800\,$\pm$\,29     & 0.074\,$\pm$\,0.001 \\
Rubric Based                            & 3,519\,$\pm$\,19     & 0.028\,$\pm$\,0.001 \\
Recurrent + Chain of Thought            & 3,458\,$\pm$\,20     & 0.045\,$\pm$\,0.001 \\
Calibrated Rewrite                      & 952\,$\pm$\,2        & 0.047\,$\pm$\,0.001 \\
Chain of Thought                        & 3,459\,$\pm$\,18     & 0.027\,$\pm$\,0.001 \\
HyDE                                    & 1,619\,$\pm$\,5      & 0.052\,$\pm$\,0.001 \\
HyDE + Calibration                      & 1,494\,$\pm$\,5      & 0.050\,$\pm$\,0.001 \\
Expert Written Prompt                   & 1,052\,$\pm$\,2      & 0.024\,$\pm$\,0.001 \\
Claim-Calibrated Generation             & 987\,$\pm$\,2        & 0.024\,$\pm$\,0.001 \\
Activity kNN + Prior Cohort Statistics  & 992\,$\pm$\,1        & 0.025\,$\pm$\,0.001 \\
Activity kNN Retrieval                  & 988\,$\pm$\,1        & 0.025\,$\pm$\,0.001 \\
25\% of History Only                  & 998\,$\pm$\,2        & 0.007\,$\pm$\,0.000 \\
Expert Written Prompt + Assignment      & 1,058\,$\pm$\,2      & 0.024\,$\pm$\,0.001 \\
Prior Cohort Statistics                 & 994\,$\pm$\,1        & 0.025\,$\pm$\,0.001 \\
Expert Written Prompt + 50-Word Cap     & 313\,$\pm$\,1        & 0.023\,$\pm$\,0.001 \\
Context-Free Baseline                   & 42\,$\pm$\,0         & -- \\
\bottomrule
\end{tabular}
\caption{Representation length and generation cost for each method. Length is measured in characters per student, and cost is the average Gemini 3.1 Pro Preview generation cost per student. Values are mean $\pm$ SEM across students; Full History and Context-Free Baseline have no generation cost.}
\label{tab:cpp_conceptual_length_cost}
\end{table}

\begin{table}[!ht]
\centering
\footnotesize
\setlength{\tabcolsep}{5pt}
\begin{tabular}{lccccc}
\toprule
\textbf{Method} & \textbf{Course 1} & \textbf{Course 2} & \textbf{Course 3} & \textbf{Overall} & \textbf{Length (chars)} \\
\midrule
Full History & 0.329\,$\pm$\,0.013 & 0.479\,$\pm$\,0.018 & 0.716\,$\pm$\,0.014 & 0.499\,$\pm$\,0.009 & 86,119\,$\pm$\,2,060 \\
Recurrent + Initial HyDE & \textbf{0.185\,$\pm$\,0.010} & 0.180\,$\pm$\,0.013 & 0.294\,$\pm$\,0.014 & \textbf{0.221\,$\pm$\,0.007} & 4,800\,$\pm$\,29 \\
Recurrent + Rubric Based & 0.178\,$\pm$\,0.010 & \textbf{0.189\,$\pm$\,0.014} & 0.296\,$\pm$\,0.014 & \textbf{0.221\,$\pm$\,0.007} & 4,872\,$\pm$\,33 \\
Rubric Based & 0.177\,$\pm$\,0.010 & 0.172\,$\pm$\,0.013 & \textbf{0.304\,$\pm$\,0.014} & 0.219\,$\pm$\,0.007 & 3,519\,$\pm$\,19 \\
Recurrent + HyDE & 0.182\,$\pm$\,0.010 & 0.187\,$\pm$\,0.014 & 0.279\,$\pm$\,0.014 & 0.216\,$\pm$\,0.007 & 4,737\,$\pm$\,28 \\
Recurrent + Chain of Thought & 0.147\,$\pm$\,0.010 & 0.145\,$\pm$\,0.012 & 0.219\,$\pm$\,0.013 & 0.171\,$\pm$\,0.007 & 3,458\,$\pm$\,20 \\
Chain of Thought & 0.131\,$\pm$\,0.009 & 0.141\,$\pm$\,0.012 & 0.222\,$\pm$\,0.012 & 0.165\,$\pm$\,0.006 & 3,459\,$\pm$\,18 \\
HyDE & 0.150\,$\pm$\,0.009 & 0.139\,$\pm$\,0.011 & 0.166\,$\pm$\,0.011 & 0.153\,$\pm$\,0.006 & 1,619\,$\pm$\,5 \\
Calibrated Rewrite & 0.151\,$\pm$\,0.009 & 0.138\,$\pm$\,0.011 & 0.157\,$\pm$\,0.010 & 0.150\,$\pm$\,0.006 & 952\,$\pm$\,2 \\
Expert Written Prompt & 0.152\,$\pm$\,0.009 & 0.127\,$\pm$\,0.011 & 0.162\,$\pm$\,0.011 & 0.149\,$\pm$\,0.006 & 1,052\,$\pm$\,2 \\
HyDE + Calibration & 0.146\,$\pm$\,0.009 & 0.130\,$\pm$\,0.011 & 0.166\,$\pm$\,0.011 & 0.149\,$\pm$\,0.006 & 1,494\,$\pm$\,5 \\
Activity kNN Retrieval & 0.142\,$\pm$\,0.009 & 0.130\,$\pm$\,0.011 & 0.170\,$\pm$\,0.011 & 0.148\,$\pm$\,0.006 & 988\,$\pm$\,1 \\
Activity kNN + Prior Cohort Statistics & 0.136\,$\pm$\,0.009 & 0.138\,$\pm$\,0.012 & 0.164\,$\pm$\,0.011 & 0.146\,$\pm$\,0.006 & 992\,$\pm$\,1 \\
Prior Cohort Statistics & 0.143\,$\pm$\,0.009 & 0.130\,$\pm$\,0.011 & 0.158\,$\pm$\,0.011 & 0.145\,$\pm$\,0.006 & 994\,$\pm$\,1 \\
Expert Written Prompt + Assignment & 0.123\,$\pm$\,0.009 & 0.133\,$\pm$\,0.011 & 0.170\,$\pm$\,0.011 & 0.142\,$\pm$\,0.006 & 1,058\,$\pm$\,2 \\
Claim-Calibrated Generation & 0.149\,$\pm$\,0.009 & 0.129\,$\pm$\,0.011 & 0.139\,$\pm$\,0.010 & 0.140\,$\pm$\,0.006 & 987\,$\pm$\,2 \\
25\% of History Only & 0.132\,$\pm$\,0.009 & 0.129\,$\pm$\,0.011 & 0.158\,$\pm$\,0.011 & 0.140\,$\pm$\,0.006 & 998\,$\pm$\,2 \\
Expert Written Prompt + 50-Word Cap & 0.090\,$\pm$\,0.008 & 0.110\,$\pm$\,0.011 & 0.119\,$\pm$\,0.009 & 0.105\,$\pm$\,0.005 & 313\,$\pm$\,1 \\
Context-Free Baseline & 0.083\,$\pm$\,0.005 & 0.109\,$\pm$\,0.009 & 0.086\,$\pm$\,0.006 & 0.090\,$\pm$\,0.004 & 42\,$\pm$\,0 \\
\bottomrule
\end{tabular}
\caption{Exact-work prediction results for all methods. Scores are mean PromptNCE probabilities assigned to the true future work trajectory, reported as mean $\pm$ SEM across students. Length is measured in characters per student.}
\label{tab:predict_code_full}
\end{table}

\end{document}